\pdfoutput=1
\documentclass[final,5p,times,twocolumn]{elsarticle}
\usepackage[T1]{fontenc}
\usepackage[utf8]{inputenc}
\usepackage{amsmath,amssymb,amsfonts}
\usepackage{algorithmic}
\usepackage{booktabs,multirow,array}
\usepackage{textcomp}
\usepackage{xcolor}
\usepackage{url}
\let\path\url
\providecommand{\href}[2]{#2}
\usepackage[font=small]{caption}
\usepackage{subcaption}
\usepackage{listings}
\biboptions{numbers,sort&compress}
\journal{Swarm and Evolutionary Computation}

\newcommand{\rmsevalid}{\ensuremath{\mathrm{RMSE}_{\mathrm{valid}}}}
\newcommand{\rmsetest}{\ensuremath{\mathrm{RMSE}_{\mathrm{test}}}}

\newcommand{\seer}{SEER}
\newcommand{\resistors}{Resistors}
\newcommand{\pressure}{Pressure}
\newcommand{\friction}{Friction}
\newcommand{\successregion}{success region}

\newcommand{\successrate}{success rate}
\newcommand{\Successrate}{Success rate}
\newcommand{\successrateadj}{success-rate}
\newcommand{\psucc}{\ensuremath{p_{\rm succ}}}

\newcommand{\chigh}{c_{\mathrm{hi}}}
\newcommand{\rcap}{r_{\mathrm{cap}}}

\newcommand{\cfg}[2]{\textsf{#1}$_{\textsf{#2}}$}

\begin{document}
\begin{frontmatter}
\title{Beyond Blind Operators: Large Language Models as Semantic Guides in Evolutionary-Based Symbolic Regression}

\author[ciirc]{Ji\v{r}\'i Kubal\'ik\corref{cor1}}
\ead{jiri.kubalik@cvut.cz}
\author[ciirc]{Erik Derner}
\ead{erik.derner@cvut.cz}
\author[ciirc]{Na\v{d}a Fu\v{c}elov\'a}
\ead{fucelnad@fit.cvut.cz}
\author[ciirc,delft]{Robert Babu\v{s}ka}
\ead{r.babuska@tudelft.nl}
\cortext[cor1]{Corresponding author}

\affiliation[ciirc]{organization={Czech Institute of Informatics, Robotics and Cybernetics, Czech Technical University in Prague},
 addressline={Jugosl\'avsk\'ych partyz\'an\r{u} 1580/3},
 postcode={160 00}, city={Prague 6}, country={Czech Republic}}
\affiliation[delft]{organization={Department of Cognitive Robotics, Delft University of Technology},
 addressline={Mekelweg 2}, postcode={2628 CD}, city={Delft}, country={The Netherlands}}

\begin{abstract}
Genetic programming (GP) and other evolutionary methods remain widely used for symbolic regression, but their operators and strategies typically remain unchanged throughout a run, and variation perturbs and recombines expressions at random. Large language models (LLMs) offer a way to make this search informed and dynamic. We investigate how much a low-cost, lightweight LLM can contribute when GP performs the search, which operations benefit most from its assistance, and at what token cost. To this end, we introduce \seer{} (Semantic Evolutionary Equation Regression), which delegates parent selection, variation, or survival to GPT-4.1 mini every fourth generation. We evaluate \seer{} on a synthetic parallel-resistor law and noisy laboratory data from a fermenter and a disc rotating under dry friction. In matched GP-run snapshots, LLM crossover/mutation gives the most consistent improvement to the validation front. In complete runs, it also enters the success region more often and earlier than GP on the friction problem, as does analysis-based generation on the resistor problem. No LLM configuration does so on the fermenter problem. Among runs that enter the region, a lower best test RMSE than GP appears only once, for analysis-based generation on the friction problem. The mechanisms also differ in cost: analysis-based generation has the lowest median input-token use per run, while LLM survival has the lowest recorded API charge.
\end{abstract}
\end{frontmatter}

\section{Introduction}

Symbolic regression (SR) searches the space of mathematical expressions for a model that explains given data~\cite{Koza,Schmidt_2009}. It assumes no functional form a priori and returns explicit, interpretable models, but the search is NP-hard~\cite{Virgolin_2022}. Evolutionary algorithms, in particular various forms of genetic programming (GP)~\cite{Koza,Augusto_2000}, remain widely used for SR, for example in PySR~\cite{Cranmer_2023} and Operon~\cite{Burlacu_2020}, and in hybrid GP--gradient methods~\cite{Kubalik_2025}.

Genetic operators and strategies of the evolutionary search are typically static: they stay the same throughout the run, regardless of the state of the search. Variation operators are also, to some extent, blind. They mostly generate new expressions at random, while perturbing and combining the parental ones with no notion of what the expressions mean or which of their parts cause the error. Semantic GP operators~\cite{Vanneschi_2014} use the values of expressions on the data, but not their symbolic form. In contrast, parent selection and survival act on several measures, such as error, complexity, and validity of each expression, and use concepts from multi-objective optimization to turn these measurements into appropriate decisions~\cite{Deb_2002,Liu_2022,Haider_2023}.

Large language models (LLMs) can guide evolutionary search by reading, simplifying, and generating expressions using their prior knowledge of mathematical forms and physical laws.
In \emph{LLM-assisted} methods, an evolutionary algorithm runs the search and calls the LLM for some of its operations, mainly to create offspring~\cite{Meyerson_2024_LMX,Shojaee_2024,Grayeli_2024,ELEI_2026,Harvey_2025} and sometimes to select parents~\cite{Liu_2024_LMEA,Hemberg_2024} or survivors~\cite{Hemberg_2024}.
LLMs have also been used as surrogates to predict candidate quality and guide preselection in expensive optimization~\cite{Hao_2024_LAEA}.
In \emph{LLM-supported} methods, the LLM informs the search from outside its loop, for example, by retrieving building blocks or designing a selection operator offline~\cite{Guo_PNAS_2025,Zhang_2025_MetaSR}.
\emph{Agentic} methods, the most capable so far~\cite{Xia_2026,Pang_2026_DE}, let the LLM drive the search itself. The LLM analyzes data with code, calls fitting tools and classical SR engines, keeps a memory of earlier attempts, and reflects on failures~\cite{Xia_2026,Yang_2026_KeplerAgent, Su_2026_STRIDE,Zhao_2026_ASR,Pang_2026_DE}.

However, this capability comes at a price. LLM-based solvers are estimated to use $0.7$ to $3.8$ million tokens and up to about seven hours per problem~\cite{Su_2026_STRIDE}. Agentic behavior also relies on capable models obtained, for example, by reinforcement learning or by fine-tuning~\cite{Xia_2026,Zhao_2026_ASR}.

Existing LLM-assisted methods do not establish which evolutionary operations benefit most from LLM assistance. Each method fixes in advance which operations the LLM performs. In LMX~\cite{Meyerson_2024_LMX}, the LLM serves as the crossover operator and creates every offspring. ALEGP~\cite{ALEGP_2025} calls the LLM only when evolution stagnates. In LLM\_GP~\cite{Hemberg_2024}, the LLM performs all operators, including selection, crossover, mutation, and replacement, in every generation. In LLM\_GP, for example, dropping LLM selection and replacement halved the cost of a run, although the effect on solution quality was not reported~\cite{Hemberg_2024}. LaSR~\cite{Grayeli_2024} adds LLM-based initialization, mutation, and crossover to PySR~\cite{Cranmer_2023}, which keeps its own versions of these operations. Each time PySR applies one of them, it uses the LLM version instead with a probability $p$ that is shared by all three operations and fixed during a run. To the best of our knowledge, no study compares each LLM mechanism with the GP mechanism it replaces.

A very recent study\mbox{~\cite{Takehi_2026_WSP}} shows that a frontier general-purpose LLM can read neural network weights and infer what the network computes. The LLM can also edit or write the weights directly, without gradient-based training. Its edits improved trained networks, and networks it wrote from scratch competed with networks trained by reinforcement learning.
These findings suggest that an LLM may also interpret and modify symbolic expressions and use this information to select parents and survivors.
Since analytical expressions are far more compact and readable than weights, a lightweight LLM may suffice.

We investigate which GP operations benefit most from LLM assistance in solution quality and convergence speed, and quantify the associated token cost.

We hypothesize that a lightweight model can perform these operations by applying its knowledge of mathematical forms to the individuals shown in the prompt. GP manages the search, so the LLM's task is limited to these operations. We therefore use GPT-4.1 mini, a low-cost, off-the-shelf model without reasoning capability or further training.
Furthermore, we implement the LLM mechanisms in a token-efficient manner using an \emph{interleaved} schedule, in which the LLM is invoked only in every fourth generation, while GP handles all remaining generations.

To test the hypothesis, we build \seer{} (Semantic Evolutionary Equation Regression) on top of DEAP~\cite{Fortin_2012}. In \seer{}, parent selection, variation, and survival can each be performed by GP or by an LLM.
The prompts show the variables only as $x_0, x_1, \dots$ and contain no units, constraints, problem descriptions, data samples, or distributions of the input and target variables. The LLM is therefore unlikely to identify the problem or recall its law.
In the survival prompt, each candidate is described only by indicators such as its error, complexity, and operator counts. The GP counterparts are deliberately standard: subtree crossover and mutation, crowded tournament selection, and NSGA-II survival.
Our comparison isolates the effects of LLM mechanisms against standard GP counterparts; stronger GP operators and strategies~\cite{Cranmer_2023,Burlacu_2020,Vanneschi_2014} may reduce the observed differences.

We test \seer{} on three problems. \resistors{} is a synthetic benchmark whose output is the equivalent resistance of two parallel resistors, so the exact law is known. The other two problems use noisy laboratory measurements and have no known law. \pressure{} models how the headspace pressure of a fermenter changes with the air flow and the position of the outlet valve. \friction{} models the angular acceleration of a motor-driven disc braked by dry friction as a function of the disc's angle, its angular velocity, and the motor voltage.

We compare complete \seer{} runs with GP under a fixed generation budget and use paired experiments from identical GP-evolved populations to examine immediate and delayed mechanism effects. We evaluate entry into a \successregion{} bounded by model complexity and test root-mean-square error (\rmsetest{}), solution quality within that region, and token use and API charges.

The main contributions of this paper are:
\begin{enumerate}
  \item We develop \seer{} as a testbed for comparing each LLM mechanism with the GP mechanism it replaces. Paired experiments apply either the LLM mechanism or its GP counterpart to the same GP-evolved population, which isolates the mechanism's effect.

  \item We show that in paired experiments, LLM crossover and mutation of selected parents improve the trade-off between error and model complexity most consistently, and the gain persists. In complete runs, gains in reaching the \successregion{} and in solution quality depend on the mechanism and problem.

  \item We characterize how LLM assistance changes offspring, parent choice, and survival.

  \item We quantify the token use and API charges of each LLM mechanism. Generating offspring from an analysis of the best and worst individuals uses the fewest input tokens, LLM survival incurs the lowest charge, and every mechanism costs only cents per run.
\end{enumerate}

The rest of the paper is organized as follows. Section~\ref{sec:related} reviews related work. Section~\ref{sec:method} describes \seer{}, its GP and LLM mechanisms, and the configurations. Section~\ref{sec:setup} describes the test problems, the experiments, and the evaluation protocol. Section~\ref{sec:results} presents the results, Section~\ref{sec:discussion} discusses them, and Section~\ref{sec:conclusion} concludes the paper. Appendix~\ref{app:prompts} lists the prompts of the LLM mechanisms.

\section{Related Work}\label{sec:related}

We review systems that use an LLM inside evolutionary search, grouped by the mechanism the LLM performs, and then agentic solvers and the budgets of LLM-based SR methods.

\subsection{LLM for generating and refining expressions}\label{sec:rw-proposer}

Most systems use the LLM to propose expressions and leave scoring and retention to numerical components. LMX~\cite{Meyerson_2024_LMX} showed that an LLM prompted with a few parents acts as a crossover operator, and FunSearch~\cite{Romera_2024} established the propose-and-evaluate loop for program search that evolutionary coding agents such as AlphaEvolve~\cite{Novikov_2025_AlphaEvolve} and ShinkaEvolve~\cite{Lange_2025_Shinka} scale up. In SR, ICSR~\cite{Merler_2024} and the method of Sharlin and Josephson~\cite{Sharlin_2025} refine equations in context. LLM-SR~\cite{Shojaee_2024} evolves equation skeletons written as Python programs and prompts the model with a description of the problem and its variables. CoEvo~\cite{Guo_2025} organizes proposals in an idea tree with a knowledge library, and LaSR~\cite{Grayeli_2024} adds concept-guided LLM operators to PySR. Within tree-based GP, ALEGP~\cite{ALEGP_2025} calls the LLM only when evolution stagnates, and ELEI~\cite{ELEI_2026} proposes new structures from the elite set and a data summary under fitness-based selection. In Cartesian GP, Hurta et al.~\cite{Hurta_2026} test a locally run Llama~3 8B model as the only mutation operator of a $(1+4)$ evolution strategy. On 38 regression tasks, the LLM operator lowers the error fastest early in the run, but it is evaluated over only 40 generations. For dynamical systems, LLM-ODE~\cite{LLMODE_2026} and LLM-ACES~\cite{Abhyankar_2026_ACES} use the LLM to mine patterns from elite equations or to propose operator priors, respectively. Harvey et al.~\cite{Harvey_2025} use a multimodal LLM, which proposes formulas from a plot of the data, as the variation operator of a genetic algorithm. Other systems retrieve symbolic building blocks from a knowledge base~\cite{Guo_PNAS_2025,RAGSR_2024}.
\seer{}'s LLM crossover/mutation and analysis-based generation belong to this family.
Unlike Hurta et al.~\cite{Hurta_2026}, \seer{} hands each mechanism of multi-objective GP to the LLM, one at a time, and measures its token cost.

\subsection{LLM for selecting, scoring, and retaining candidates}\label{sec:rw-selector}

Fewer systems let the LLM decide which candidates reproduce or survive. LMEA~\cite{Liu_2024_LMEA} prompts the LLM to select parents and to recombine them. LLM\_GP~\cite{Hemberg_2024} makes every evolutionary operator except fitness evaluation an LLM call.
PiSR~\cite{Taskin_2026} adds an LLM-assigned score for dimensional consistency and physical realism to the loss. IGSR~\cite{Saveliev_2026_IGSR} offers an agent that makes semantic pruning decisions in place of its own influence-based pruning. Outside SR, the co-scientist system~\cite{Gottweis_2025} ranks hypotheses in tournaments of simulated scientific debates. LLM-Meta-SR~\cite{Zhang_2025_MetaSR} and its follow-up~\cite{Zhang_2026_Selection} let the LLM synthesize a selection operator once, offline, and find the synthesized operators competitive with hand-designed ones.

\subsection{Agentic solvers}\label{sec:rw-agentic}

Agentic solvers give the LLM a loop of its own. SR-Scientist~\cite{Xia_2026} has the LLM analyze data with code and submit equations to an evaluator that fits their constants. The agent is trained end to end with reinforcement learning. KeplerAgent~\cite{Yang_2026_KeplerAgent} has the LLM prepare calls to physics-based tools rather than write equations itself. STRIDE~\cite{Su_2026_STRIDE} pairs an equation generator with critic and executor agents and triggers their reflection by a rule. A-SR~\cite{Zhao_2026_ASR} coordinates role-specialized agents through a rule-based policy and reports that a fixed rotation of roles is insufficient. Deliberate Evolution~\cite{Pang_2026_DE} uses the LLM to propose equation skeletons and to distill experience into a memory, while explicit modules control the search. ASPIRE\cite{Derner_2026_ASPIRE} lets an LLM agent choose and implement identification methods that build closed-form models from measured data, optionally guided by system descriptions and physical requirements. In each of these systems, the LLM proposes candidates, and numerical components fit and score them. \seer{} is a lighter alternative: GP keeps the search loop, and the LLM performs one of its mechanisms at a time.

\subsection{Budgets}\label{sec:rw-budgets}

LLM-based SR methods state their budgets in different units, such as samples~\cite{Pang_2026_DE} or candidate expressions~\cite{Su_2026_STRIDE}.
Su et al.~\cite{Su_2026_STRIDE} estimate that the token use per problem differs by a factor of about five among the methods they compare.
Hurta et al.~\cite{Hurta_2026} measure the cost of their LLM mutation for Cartesian GP in time and find it about an order of magnitude slower than point mutation.
We report the tokens and the API charge per run (Table~\ref{tab:token-cost}).

\section{The \seer{} Framework}\label{sec:method}

\seer{} is a genetic programming (GP) system built on DEAP~\cite{Fortin_2012}. Each generation has three stages: parent selection, variation, and survival.
In the following text, we use the term \emph{mechanism} to refer to a procedure that implements the stage.
Note that LLM analysis-based generation spans parent selection and variation by producing offspring without separately selecting parents.
A \emph{configuration} specifies which GP or LLM mechanisms are used in a complete run and the generations on which they act. The GP reference configuration uses standard GP mechanisms throughout (Section~\ref{sec:gp-mechanisms}). Each of the four LLM configurations activates one LLM mechanism on scheduled generations; GP handles the other stages, except that analysis-based generation omits separate parent selection. All configurations share the representation, evaluation with constant fitting, offspring validation, and, for a given seed, the initial population.
Figure~\ref{fig:generation} outlines one generation.

\begin{figure}[t]
  \footnotesize
  \begin{algorithmic}[1]
    \REQUIRE population $P$ of 50 evaluated individuals; performers $(s,v,u)$ of the three stages in this generation
    \IF{$v$ is analysis-based generation}
      \STATE $O \leftarrow \textsc{Analyze-and-generate}(P, v)$ \COMMENT{patterns, then 50 children}
    \ELSE
      \STATE $Q \leftarrow \textsc{Select}(P, s)$ \COMMENT{50 parent pairs or single parents}
      \STATE $O \leftarrow \textsc{Vary}(Q, v)$ \COMMENT{one child per pair or parent}
    \ENDIF
    \FORALL{$o \in O$}

      \STATE $\textsc{Fit-Constants}(o)$
      \STATE $\textsc{Get-Objectives}(o)$
    \ENDFOR
    \STATE $P \leftarrow \textsc{Survive}(P \cup O, u)$ \COMMENT{50 of 100 candidates}
  \end{algorithmic}
  \caption{One \seer{} generation. The configuration sets the performers $s$, $v$, and $u$ of parent selection, variation, and survival according to its schedule (Section~\ref{sec:orchestrators}); analysis-based generation omits separate parent selection. Every LLM step validates its outputs, retries, and leaves whatever is still missing to its GP counterpart (Section~\ref{sec:validation}).}
  \label{fig:generation}
\end{figure}

\subsection{Representation, objectives, and evaluation}\label{sec:representation}

A candidate model is an expression tree written in functional prefix notation, e.g.\ \texttt{add(mul(x0, 1.5), sin(x1))}. Its terminals are the input variables $x_0, x_1, \dots$ and floating-point constants, which GP operators draw uniformly from $[-1, 1]$. The function set is chosen for each problem from unary and binary operators and functions provided by DEAP. Division by a value whose absolute value is below $10^{-12}$ returns $1$.

The data are split into training, validation, and test sets. Every new individual first has its constants fitted on the training set by the trust-region reflective least-squares method of SciPy (at most 50 function evaluations), and the fitted values are written back into the individual. It is then evaluated on two objectives, both minimized: \rmsevalid{} (the RMSE on the validation set) and the complexity (the number of nodes in its expression tree). A data point at which the prediction fails or is not finite contributes a squared error of $10^{6}$.

Selection and survival rely on the non-dominated rank and the crowding distance of NSGA-II~\cite{Deb_2002}. The test set is used only for reporting; no component of the search, including the prompts, sees it. The initial population consists of 50 distinct random individuals generated by the ramped half-and-half method with depths $2$--$5$.

\subsection{GP mechanisms}\label{sec:gp-mechanisms}

The GP mechanisms are deliberately standard. Parent selection uses \emph{crowded tournament selection}. A tournament draws three distinct individuals from the population at random and returns the one with the lowest non-dominated rank and, among equal ranks, the largest crowding distance, i.e., the best of them under the crowded-comparison operator of NSGA-II~\cite{Deb_2002}. Parent selection produces 50 parent sets per generation. With probability $0.75$, a set holds two parents for a crossover, and otherwise one parent for a mutation. Variation creates one child per parent set. Crossover is DEAP's \emph{one-point subtree crossover}, followed by a mutation with probability $0.2$. Mutation applies one of four operators with equal probability: node replacement, replacement of a random subtree by a new random subtree of depth $1$--$3$, resampling of one constant, or insertion of a new function above a random subtree. Children of height above $7$ (with the root at depth $0$) are trimmed: every function node at depth $7$ is replaced, together with its subtree, by a randomly chosen terminal of that subtree. The survival strategy is the \emph{$(\mu+\lambda)$ truncation of NSGA-II}: the 50 parents and the 50 offspring are sorted into non-dominated fronts, and the next population is filled front by front, in order of decreasing crowding distance within a front. A candidate that has the same tree structure as an already accepted one, with all constants within $0.1$ of the corresponding ones, is skipped; skipped candidates fill the population only if a pass over all 100 candidates yields fewer than 50 individuals.

\subsection{LLM mechanisms}\label{sec:llm-mechanisms}

The four LLM mechanisms comprise two ways to generate offspring and one each for parent selection and survival. Each request is a fresh conversation that starts with two messages: a system prompt that sets the role, the allowed operators and variables, the output format, and hard rules; and a user prompt with the data of the request. No history is carried over between requests or generations.
Each input column is named $x_i$, and prompts omit original variable names, units, constraints, and problem descriptions. The LLM receives only the expressions and numerical values shown in the prompts, making it unlikely to identify the system and recall its law.
All errors shown in the prompts are \rmsevalid{} values, and the complexity of an individual appears in them as the field \texttt{size}. Appendix~\ref{app:prompts} lists all prompts.

\emph{LLM parent selection} replaces the crowded tournament selection. The 50 parent sets of a generation are requested in five batches of ten. Each request lists all 50 individuals with their expression, \rmsevalid{}, complexity, non-dominated rank, and crowding distance, and asks for ten lines of the form $i$ (mutate individual $i$) or $i,j$ (cross $i$ and $j$), so the LLM also autonomously chooses between crossover and mutation. The prompt lists its goals in order of priority: prefer individuals from the best non-dominated fronts; among individuals of the same rank and similar \rmsevalid{}, prefer the less complex one; and keep the choice diverse by preferring a large crowding distance, avoiding near-identical expressions, and mixing different shapes, sizes, and operators. No individual may serve as a parent more than five times per generation: later requests list the individuals that have reached this cap, and the validator rejects any selection that would exceed it. The children are then created by GP variation.

\emph{LLM crossover/mutation} replaces subtree crossover and mutation and receives its parents from the selection mechanism, again in batches of ten. Each request lists ten tasks, each a crossover of two parents or a mutation of one, with the expression, \rmsevalid{}, and complexity of each parent. It also lists up to 20 of the most recent children of the generation as near-duplicates to avoid. The LLM returns one child per task. The prompt asks for a meaningful structural change, float constants with $10^{-6} \le |c| \le 10^{3}$, no neutral forms such as \texttt{add(x,0.0)}, and unary nesting of at most two levels. The children should be simple and should differ from their parents by more than a slight change of one constant, and from one another in structure or, if structurally similar, in their constants.

\emph{LLM analysis-based generation} replaces both parent selection and variation. In the first call, the LLM receives the ten best and the ten worst individuals of the population, each with its \rmsevalid{} and complexity. Best and worst are determined by non-dominated rank and, within a rank, by \rmsevalid{}. The LLM lists patterns typical of good expressions (W1, W2, \dots) and of poor ones (P1, P2, \dots). In the second call, within the same conversation, it generates all 50 offspring. These should exploit the W patterns and avoid the P patterns. The prompt sets the same rules for constants, neutral forms, unary nesting, and simplicity as the crossover/mutation prompt. The children must not copy any of the 20 expressions shown, and they should not be very similar to one another.

\emph{LLM survival} replaces the NSGA-II survival strategy. In each generation in which it acts, one request lists the 100 candidates, i.e., the population and its offspring, and asks for the indices of 50 of them. Each candidate is described by a single line that starts with its index, for example
\begin{center}\footnotesize
\texttt{12) front=3 | crowd=inf | rmse=1.64 | size=31 |}\\
\texttt{opsig=(4, 1, 4, 4, 2, 2) | root=add | deg=0}
\end{center}
This candidate lies in the fourth non-dominated front (\texttt{front} counts from $0$); its crowding distance within that front is infinite, which indicates that it is an extreme member of the front; its \rmsevalid{} is $1.64$, and its complexity is $31$. The vector \texttt{opsig} counts the occurrences of each allowed operator in the order given in the prompt, here the operators of \resistors{}: \texttt{add}, \texttt{sub}, \texttt{mul}, \texttt{div}, \texttt{sin}, and \texttt{tanh}. Its root operator is \texttt{add}. The flag \texttt{deg=0} means that it has no degenerate form and no unary nesting deeper than two, according to checks (ii) and (iii) of Section~\ref{sec:validation}.
The prompt omits the expression itself.
It tells the LLM to prefer the lower rank and then the larger crowding distance, and to use \rmsevalid{}, complexity, and operator counts only to break ties. It also asks the LLM to maintain at least two distinct root operators and to select at most five degenerate candidates. The LLM survival operator is thus instructed to follow the principles of NSGA-II survival loosely.

\subsection{Validation, retries, and fallback}\label{sec:validation}

Every offspring, whether produced by GP or by the LLM, passes the same checks before it is evaluated. It is rejected if it (i)~is textually identical, ignoring spaces, to one of its parents (for analysis-based generation, to one of the 20 expressions shown), to one of the last 20 children of the generation, or to a child accepted earlier in the same request; (ii)~has a degenerate form such as \texttt{add(e,0)}, \texttt{mul(e,1)}, \texttt{mul(e,0)}, or \texttt{div(e,e)}; (iii)~nests unary operators more than two levels deep; (iv)~contains a constant with $|c| > 10^{3}$ or $0 < |c| < 10^{-4}$; or (v)~has the same operator counts as at least three of the last 20 children of the generation and the children accepted earlier in the same request. An LLM child must also parse into a valid tree: only allowed operators and variables, float constants, correct arities, and a single expression per line. Unlike GP children, LLM children are not trimmed to the height limit.

Both mechanisms respond to a failed check with new attempts: the LLM makes up to five per request, and GP up to ten per child. Whatever is still missing after the last LLM attempt is supplied by the corresponding GP mechanism. If the GP attempts fail to provide the required number of valid individuals, the output with the fewest violations is used. This guarantees that every generation completes.

\subsection{Configurations and schedule}\label{sec:orchestrators}

In each generation, the configuration determines parent selection $s$ (tournament, LLM, or none), variation $v$ (GP or LLM crossover/mutation, or LLM analysis-based generation), and survival $u$ (NSGA-II or LLM); see Figure~\ref{fig:generation}. Parent selection is omitted only for analysis-based generation. Table~\ref{tab:orchestrators} defines the configurations and their labels. GP uses its standard mechanisms throughout; each LLM configuration uses its indicated LLM mechanism every fourth generation and GP otherwise. On those LLM generations, unaffected stages still use GP.

\begin{table}[t]
  \centering
  \caption{GP and the four interleaved LLM configurations. Bold entries mark LLM operations. The subscript 4 means that the LLM acts every fourth generation; other generations use GP.}
  \label{tab:orchestrators}
  \footnotesize
  \setlength{\tabcolsep}{4pt}
  \begin{tabular}{@{}l l l l@{}}
    \toprule
    \textbf{Label} & \textbf{Selection} & \textbf{Variation} & \textbf{Survival} \\
    \midrule
    GP          & tournament    & GP crossover/mutation            & NSGA-II \\
    \cfg{X}{4} & tournament    & \textbf{LLM crossover/mutation}  & NSGA-II \\
    \cfg{A}{4} & none          & \textbf{LLM analysis-based}      & NSGA-II \\
    \cfg{S}{4} & \textbf{LLM}  & GP crossover/mutation            & NSGA-II \\
    \cfg{M}{4} & tournament    & GP crossover/mutation            & \textbf{LLM} \\
    \bottomrule
  \end{tabular}
\end{table}

\section{Experimental Setup}\label{sec:setup}

We evaluate \seer{} on three problems: a synthetic one with a known law and two real-world systems with noisy measurements.

\subsection{Parallel resistors (\resistors)}\label{sec:resistors}

A synthetic benchmark widely used in the SR literature~\cite{Kubalik_2025,Kubalik_2023}: the target is the equivalent resistance of two parallel resistors, $R = R_0 R_1/(R_0+R_1)$, and the inputs $R_0$ and $R_1$ are shown in the prompts as $x_0$ and $x_1$. The training and validation sets have $500$ samples each, with inputs between $0$ and $20$ and noise whose standard deviation is about $5\%$ of that of the target. The test set has $500$ noise-free samples with inputs between $0$ and $40$; $367$ of them lie outside the training range. The exact law is known, which allows us to count the runs that recover it. Function set: $\{+,-,\times,\div,\sin,\tanh\}$.

\subsection{Rotational motion under dry friction (\friction)}\label{sec:friction}

In this laboratory setup~\cite{ANSR}, a voltage-controlled DC motor drives a vertical disc with an off-center weight, so that gravity acts on the rotation, and a felt pad pressed against the disc by a leaf spring adds dry friction to that of the bearings. The task is to model the angular acceleration $\mathrm{d}\omega/\mathrm{d}t$ (rad/s$^2$) as a function of the disc angle $\theta$ (rad, zero at the stable equilibrium), the angular velocity $\omega$ (rad/s), and the motor voltage $u$ (V); the prompts show them only as $x_0$, $x_1$, and $x_2$. The data combine driven trajectories, which start at rest under a random binary voltage, with free decays, which start from an initial angle at zero voltage and end with the disc stuck at rest. Because $\omega$ and $\mathrm{d}\omega/\mathrm{d}t$ are obtained from the measured angle by numerical differentiation, the target is noisy, and the stick-slip behavior caused by dry friction makes it discontinuous in $\omega$. Split: $1050/450/750$ samples; the training and validation sets are drawn at random from the same trajectories. No analytic ground truth is available. Function set: $\{+,-,\times,\sin,\tanh\}$.

\subsection{Pressure dynamics of a fermenter (\pressure)}\label{sec:pressure}

A 40-liter laboratory fermenter is filled with about 25 liters of water~\cite{Kubalik_2020}. Air is fed in at the bottom at a flow rate set by a mass-flow controller and leaves through an outlet valve at the top, so the pressure in the headspace depends on the air flow and on the valve position. The task is to model the rate of change of the headspace pressure, $\mathrm{d}P/\mathrm{d}t$ (bar/s), as a function of the pressure $P$ (bar), the position of the outlet valve $u_\mathrm{v}$ (\% closed), and the air flow rate $u_\mathrm{f}$ (l/min), shown in the prompts as $x_0$, $x_1$, and $x_2$. The derivative is computed from the measured pressure by a filtered numerical difference and is therefore noisy. Split: $1452/1454/1210$ samples. No analytic ground truth is available. Function set: $\{+,-,\times,\sin,\tanh\}$.

\subsection{Experiments}\label{sec:configurations}

All LLM mechanisms use GPT-4.1 mini through the OpenAI Responses API with default sampling.
The reported runs use checkers-off settings. The generation budget is 75 on \resistors{} and 150 on \pressure{} and \friction{}.

We perform complete runs and paired snapshot experiments. A \emph{complete} run starts from a random population and continues through the generation budget. GP has 100 runs on each problem; each LLM configuration has 30 complete runs. Different configurations follow different trajectories and are compared as independent samples.

A \emph{snapshot} experiment isolates one mechanism on a GP-evolved population. Each snapshot copies the population at the start of a selected generation~$g$ of a complete GP run. The nine snapshot generations are $8,16,\ldots,72$ on \mbox{\resistors{}} and $16,32,\ldots,144$ on \mbox{\pressure{}} and \mbox{\friction{}}.

Two branches start from the same 50 individuals: the GP branch follows the run's own generation~$g$, and the LLM branch uses the corresponding LLM mechanism. Crossover/mutation uses the same parents in both branches; selection changes only the parents before GP variation; survival chooses from the same candidates. Analysis-based generation has no parents, so its offspring are compared with GP offspring from the same population. Both branches then continue with GP. The continuation has three seed-matched replicates. We score all mechanisms immediately after the intervention ($k=1$) and after two further GP generations ($k=3$). The latter endpoint can reveal the effect of survival choices when retained models serve as parents. Each comparison has 30 paired seeds.

\subsection{Evaluation protocol}\label{sec:evaluation}

We define the \successregion{} by the bounds $(\chigh,\rcap)$: a model lies in it if its complexity is at most $\chigh$ and its \rmsetest{} is at most $\rcap$. Membership is evaluated post hoc on the test data. Each LLM configuration is compared with GP separately. All reported $p$ values are two-sided and uncorrected for multiple comparisons.

On \friction{} and \pressure{}, which have no known analytic law, the bounds come from a linear reference model with an intercept and at most four terms fitted on training data. Its complexity and test error give $(\chigh,\rcap)=(19,9.8138)$ on \friction{} and $(21,2.033\cdot10^{-3})$ on \pressure{}. On \resistors{}, the exact law has complexity~7; $(\chigh,\rcap)=(9,0.025)$ permits one fitted constant while requiring a close approximation to the law.

Each short run of a snapshot experiment is scored by how much its population improves on the non-dominated front $F_0$ of its snapshot in the objective space (\rmsevalid{}, complexity), called the validation front. Let $c_{\min}$ and $c_{\max}$ be the complexities of the simplest and of the most accurate model of $F_0$, and $e_0$ the \rmsevalid{} of the simplest one. Let $F_k$ be the non-dominated front of the snapshot together with the population $k$ generations later. For $c = 1, \dots, c_{\max}$, let $b_0(c)$ be the lowest \rmsevalid{} among the models of $F_0$ of complexity at most $c$, capped at $e_0$, and $b(c)$ the same quantity for $F_k$. The \emph{gain}
\begin{equation}
  \hat G = \frac{1}{c_{\max}} \sum_{c=1}^{c_{\max}} \ln \frac{b_0(c)}{b(c)}
  \label{eq:gain}
\end{equation}
is the area added to the front in (log \rmsevalid{}, complexity), divided by the number of complexity levels. The quantity $1-e^{-\hat G}$ expresses this as a geometric-mean reduction in \rmsevalid{} at equal complexity. Relative decreases below $10^{-6}$ are ignored.

\begin{figure}[t]
  \centering
  \includegraphics[width=0.75\linewidth]{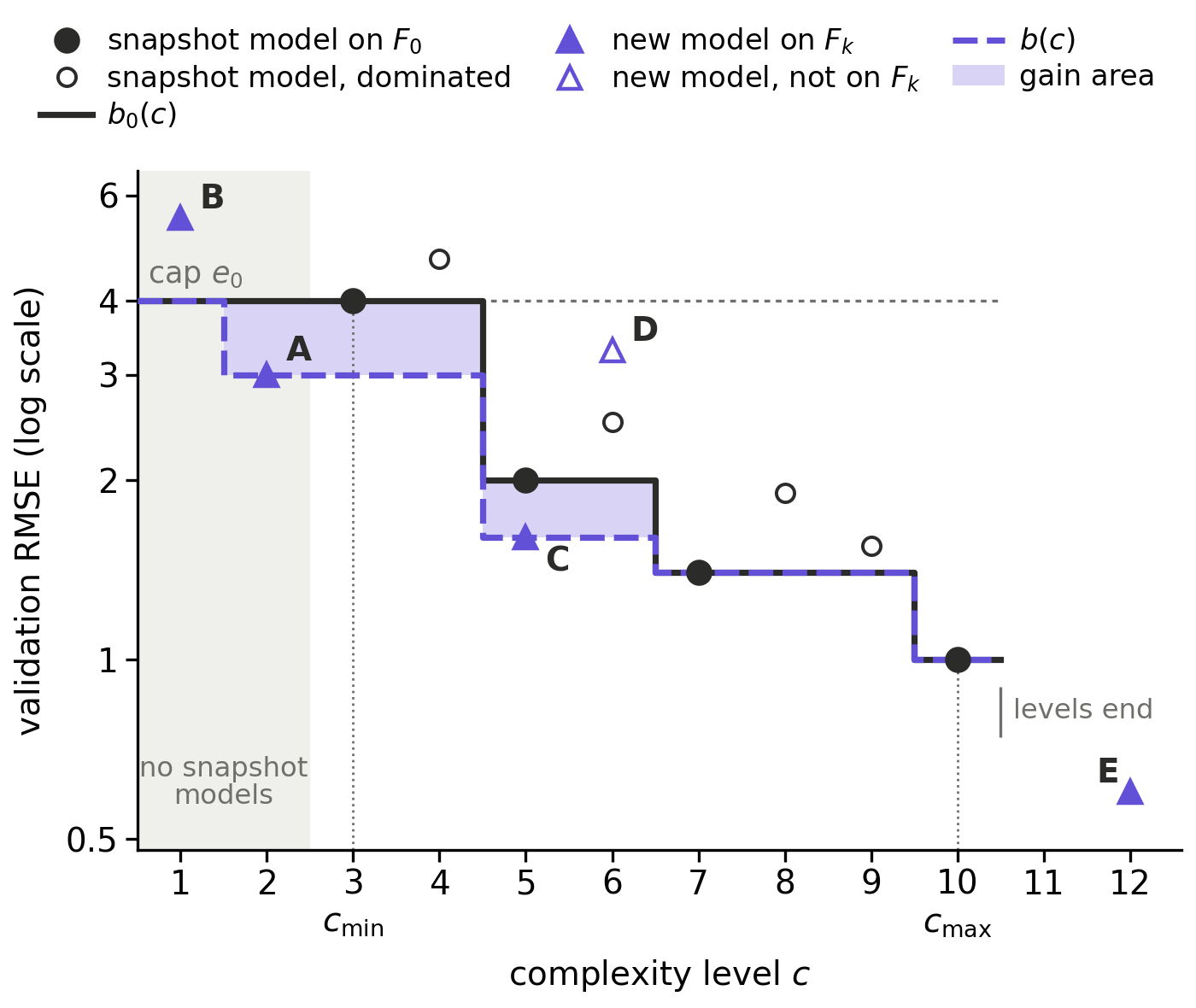}

  \caption{The gain on a schematic snapshot. New models A and C add to the gain; B, D, and E do not.}
  \label{fig:gain}
\end{figure}

Figure~\ref{fig:gain} illustrates the gain on a schematic snapshot. The shaded area between $b_0(c)$ and $b(c)$ is the sum in Equation~\eqref{eq:gain}. New models A and C add to the gain. A is simpler than every snapshot model and better than the cap $e_0$. C is better than the snapshot model of equal complexity. B is worse than $e_0$, D is dominated, and E lies above $c_{\max}$, so they add nothing.

The \successrate{} is the number of runs that reach the \successregion{} at least once within the generation budget, out of all runs, whether or not they retain the model later. We compare each LLM configuration's \successrate{} with GP by Fisher's exact test ($\psucc$). The first-attainment generation is the first generation at which a run reaches the region. We compare first-attainment generations with GP by the Mann--Whitney test ($p_{\rm attain}$), ranking runs that never reach the region after the budget. This comparison therefore reflects both the \successrate{} and timing, rather than speed conditional on success.

For solution quality within the \successregion{}, we retain the lowest \rmsetest{} among all models observed there in each run through the budget. This measure exists only for runs that reached the region. We report its median over those runs and compare each LLM configuration with GP by a two-sided Mann--Whitney test ($p_{\rm Q}$). This comparison does not measure how often the runs succeed.

We also take the lowest \rmsetest{} among all models in each run's final population, at generation 75 for \resistors{} and 150 for \pressure{} and \friction{}. We report its median over all complete runs and compare each LLM configuration with GP by a two-sided Mann--Whitney test ($p_{\rm F}$). This measure ignores model complexity, so its winning model may be overly large and may lie outside the \successregion{}. Both test-based minima are retrospective summaries; neither is used to select models during the search.

The GP and LLM branches of a snapshot form a pair. For each seed we average their gain difference over the nine snapshot generations and apply a two-sided Wilcoxon signed-rank test to the seed means. Figure~\ref{fig:snapshot-paired} also applies this test by snapshot generation and shows the matched-pairs rank-biserial effect size. The mechanism tables compare medians of seed-level means by paired Wilcoxon tests. These snapshot tests are exploratory. Logged input and output tokens and USD charges are summed per LLM generation and per run through the budget; Table~\ref{tab:token-cost} reports medians from complete usage records.

\section{Results}
\label{sec:results}

\subsection{Reaching the \successregion{}}\label{sec:res-attainment}

\begin{figure}[!t]
\centering
\begin{minipage}[t]{\columnwidth}
\vspace{0pt}
\centering
\begin{minipage}[c]{0.09\linewidth}
  \centering\rotatebox[origin=c]{90}{\footnotesize percentage of runs reaching the \successregion{}}
\end{minipage}%
\begin{minipage}[c]{0.91\linewidth}
\begin{subfigure}{\linewidth}
  \centering
  \includegraphics[width=0.9\linewidth,trim=25bp 0 0 0,clip]{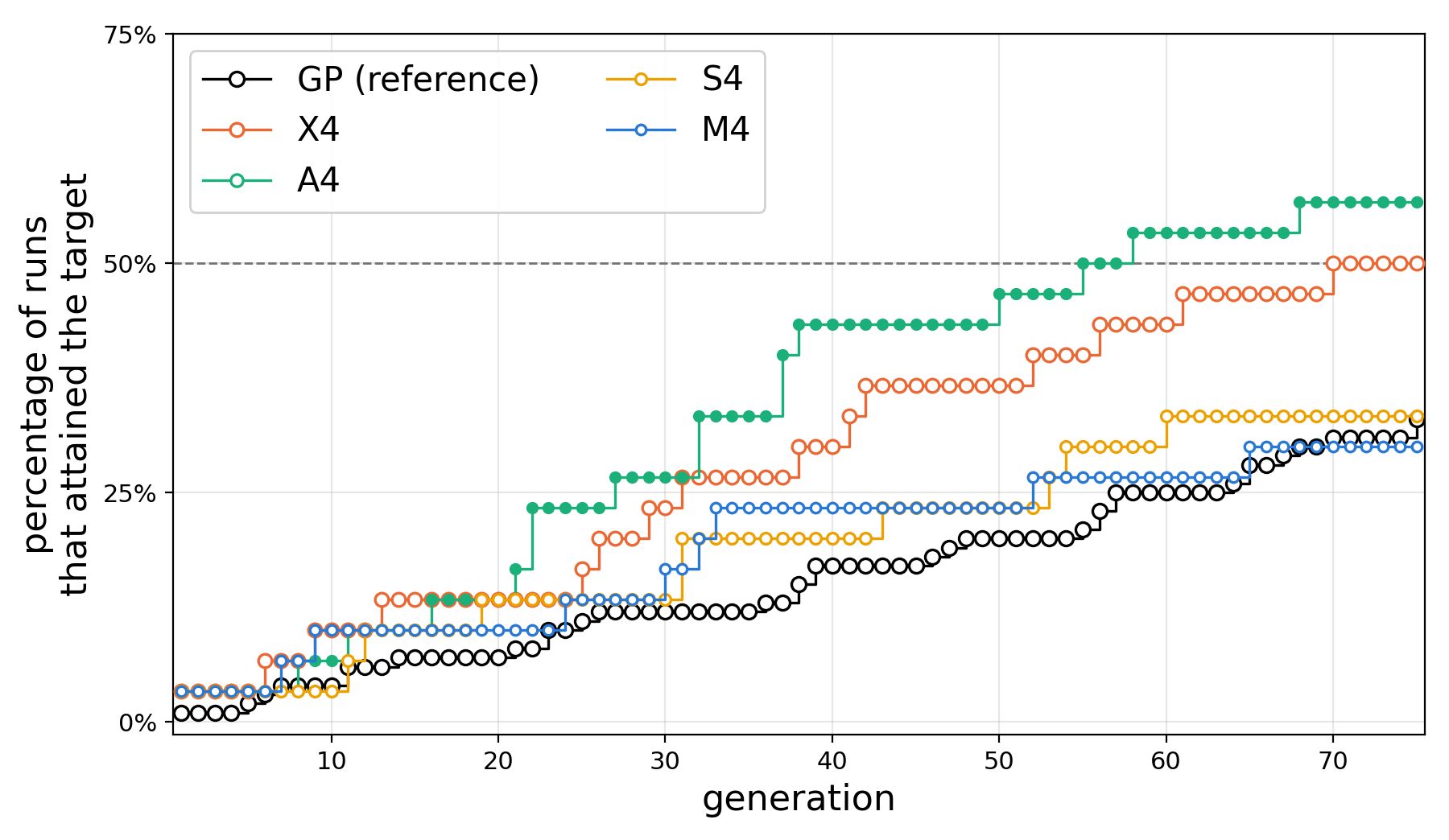}
  \caption{\resistors{}}
\end{subfigure}
\vspace{0pt}
\begin{subfigure}{\linewidth}
  \centering
  \includegraphics[width=0.9\linewidth,trim=25bp 0 0 0,clip]{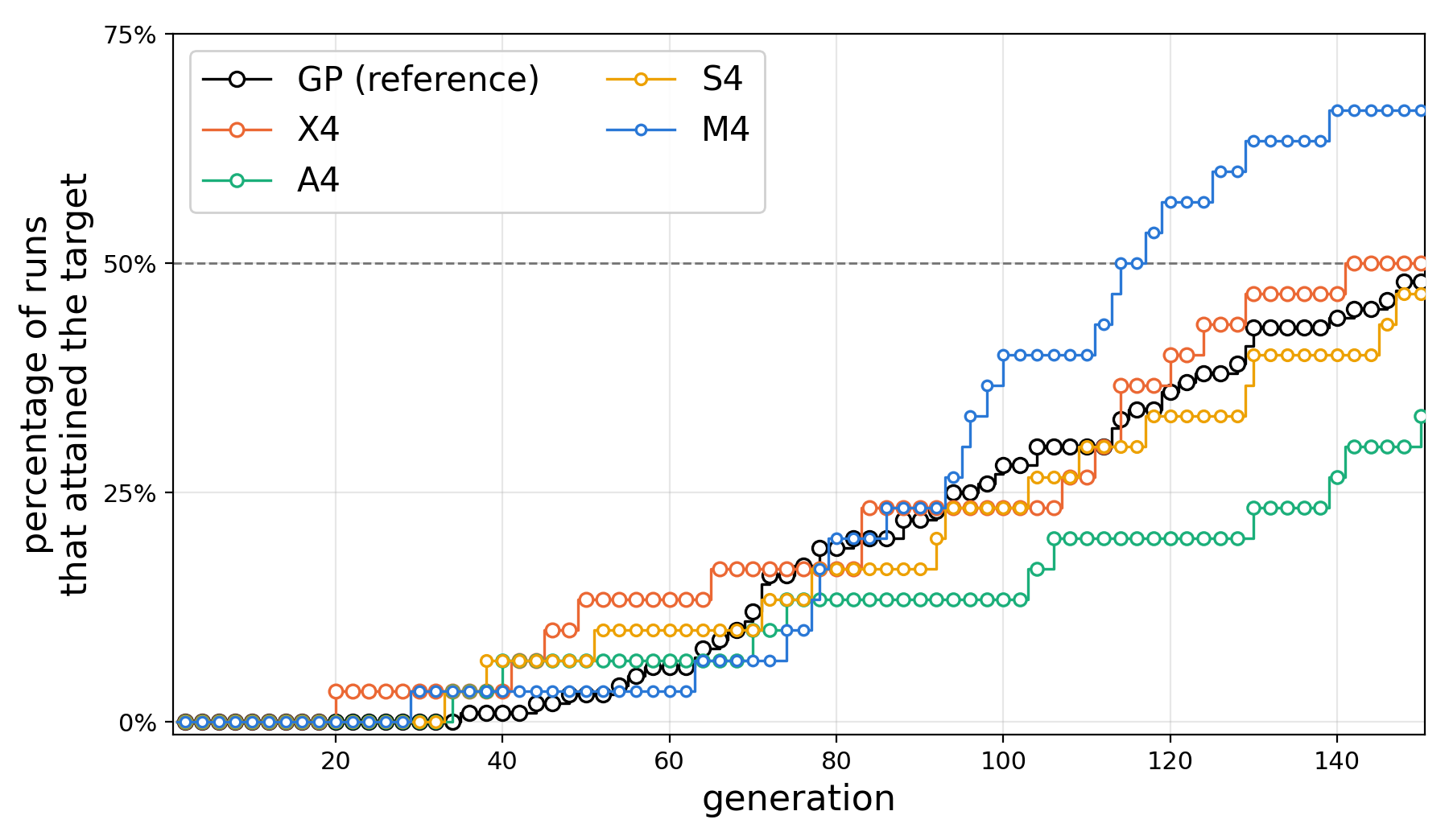}
  \caption{\pressure{}}
\end{subfigure}
\vspace{0pt}
\begin{subfigure}{\linewidth}
  \centering
  \includegraphics[width=0.9\linewidth,trim=25bp 0 0 0,clip]{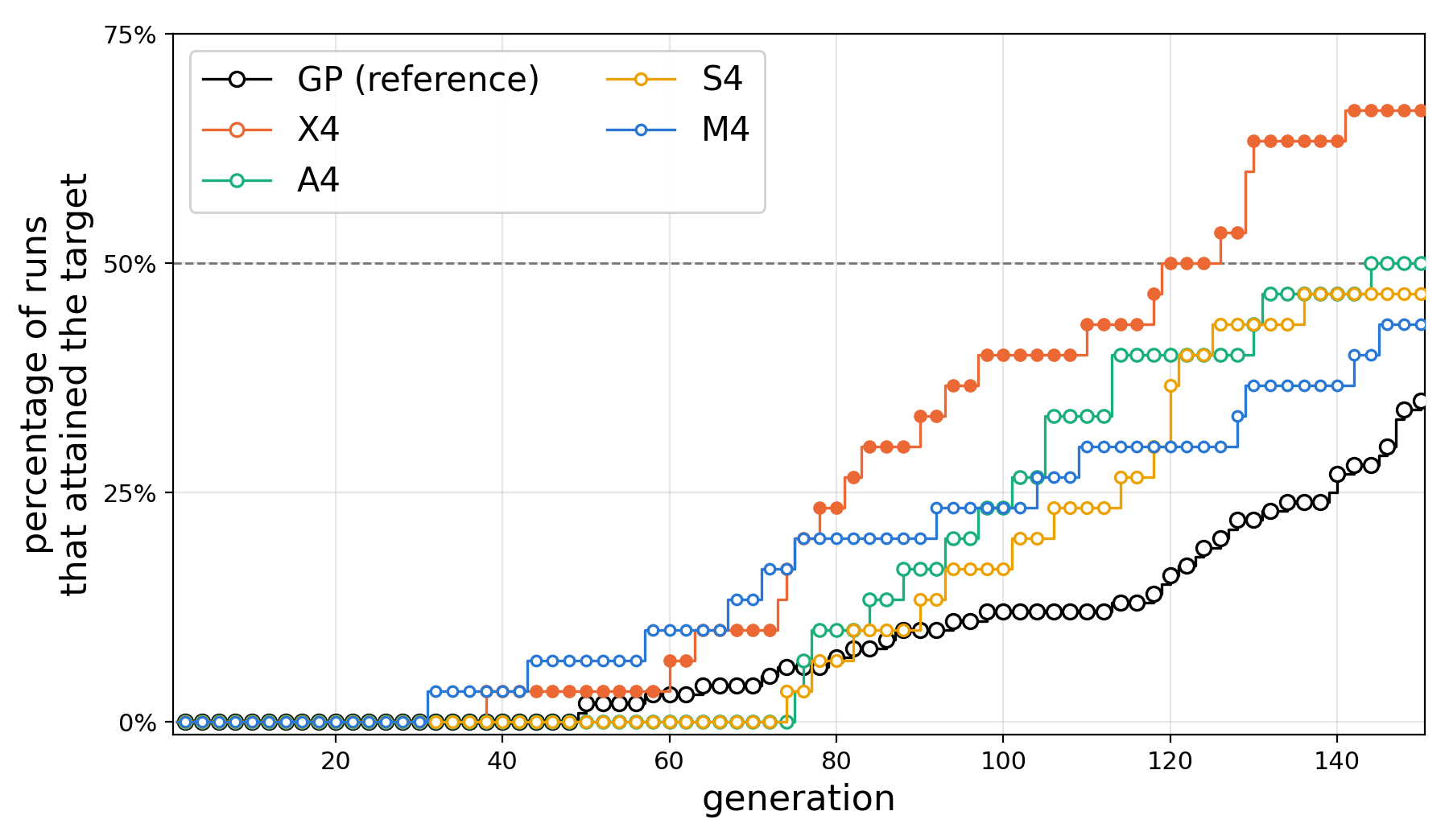}
  \caption{\friction{}}
\end{subfigure}
\end{minipage}
\caption{Cumulative percentage of runs reaching the \successregion{}. Filled markers denote LLM configurations with $p_{\rm attain}<0.05$ versus GP.}
\label{fig:attainment}
\end{minipage}
\end{figure}

Figure~\ref{fig:attainment} and Table~\ref{tab:attainment} report the complete runs of GP and of the four configurations in Table~\ref{tab:orchestrators}. For each generation of the budget, Figure~\ref{fig:attainment} gives the percentage of runs that have reached the \successregion{} by that generation. Table~\ref{tab:attainment} reports the \successrate{}s, first-attainment comparisons, and the two \rmsetest{} quality measures defined in Section~\ref{sec:evaluation}.

\begin{figure}[!t]
\centering
\begin{minipage}[t]{\columnwidth}
\vspace{0pt}
\centering
\includegraphics[width=\linewidth]{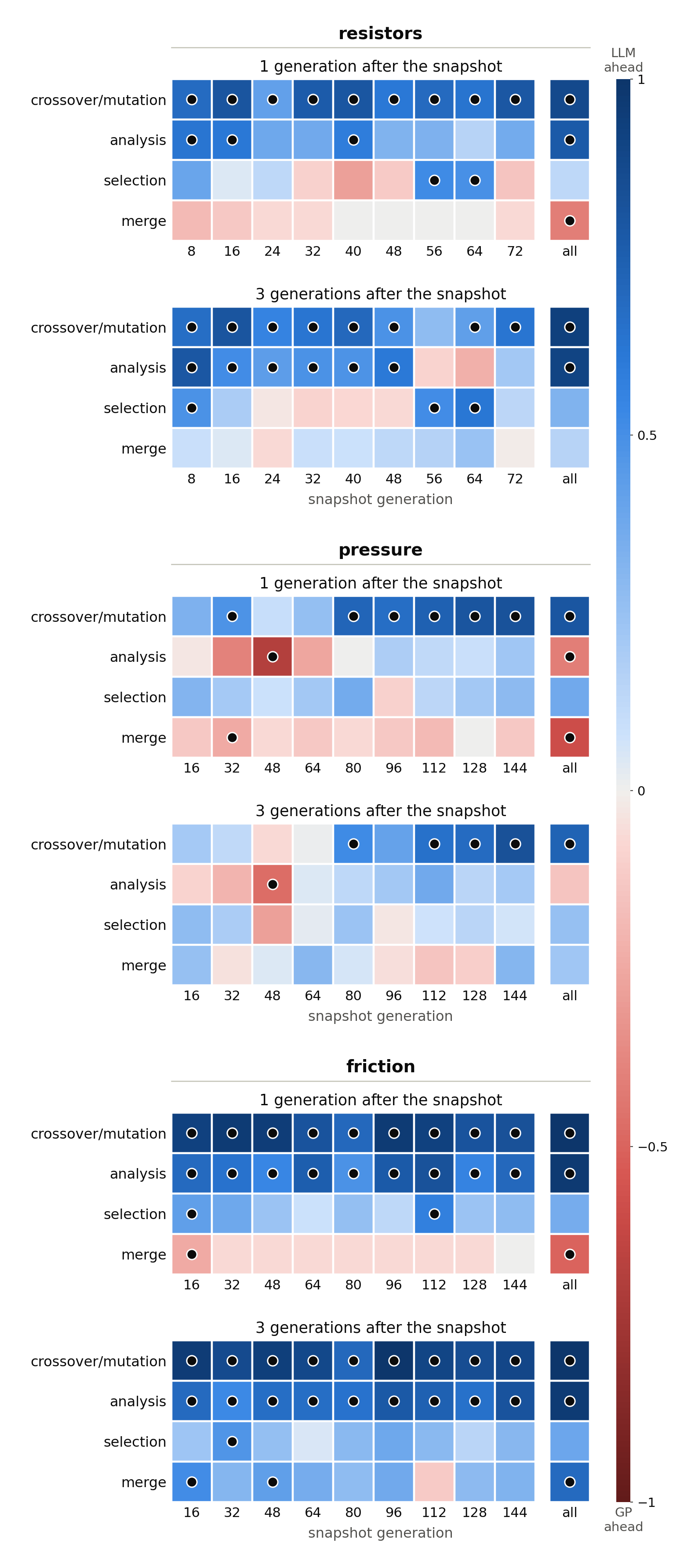}

\caption{Paired GP-run snapshots on all three problems. Color shows the rank-biserial correlation of the LLM-minus-GP validation-front gain, and dots mark $p<0.05$.}
\label{fig:snapshot-paired}
\end{minipage}
\end{figure}

\subsection{Validation-front gains in snapshots}\label{sec:res-snapshots}

Figure~\ref{fig:snapshot-paired} reports the snapshot experiments of all four mechanisms, made from the complete GP runs. It compares the LLM-versus-GP validation-front gain at equal complexity (see Section~\ref{sec:evaluation}), separately at each snapshot generation and across all nine generations within each seed (the \emph{all} column). The color shows how consistently one branch gained more across seeds, not how much more it gained. Populations are scored immediately after the intervention ($k=1$) and after two further GP generations ($k=3$).

\begin{table*}[!t]
\centering
\caption{Attainment of the \successregion{} and solution quality. The \pressure{} \rmsetest{} entries are scaled by $10^3$.}
\label{tab:attainment}
\footnotesize
\setlength{\tabcolsep}{4pt}
\begin{tabular*}{\textwidth}{@{\extracolsep{\fill}}llrrrcrcr@{}}
\toprule
 & & & & & Success region & & Final & \\
Problem & Configuration & \Successrate{} & $\psucc$ & $p_{\rm attain}$ & best \rmsetest{} & $p_{\rm Q}$ & best \rmsetest{} & $p_{\rm F}$ \\
\midrule
\resistors{} & GP & 33/100 & -- & -- & 0 & -- & 0.00710 & -- \\
 & \cfg{X}{4} & 15/30 & 0.130 & 0.057 & 0 & 0.057 & 0.00553 & 0.075 \\
 & \cfg{A}{4} & 17/30 & \textbf{0.031} & \textbf{0.007} & 0 & 0.544 & 0.00281 & 0.071 \\
 & \cfg{S}{4} & 10/30 & 1.000 & 0.766 & 0 & 0.973 & 0.00556 & 0.262 \\
 & \cfg{M}{4} & 9/30 & 0.827 & 0.989 & 0 & 0.674 & 0.00648 & 0.284 \\
\midrule
\pressure{} & GP & 48/100 & -- & -- & 1.922 & -- & 1.854 & -- \\
 & \cfg{X}{4} & 15/30 & 1.000 & 0.755 & 1.925 & 0.503 & 1.937 & 0.166 \\
 & \cfg{A}{4} & 10/30 & 0.209 & 0.140 & 1.898 & 0.975 & 1.965 & \textbf{0.046} \\
 & \cfg{S}{4} & 14/30 & 1.000 & 0.863 & 1.945 & 0.926 & 1.829 & 0.168 \\
 & \cfg{M}{4} & 20/30 & 0.0956 & 0.139 & 1.937 & 0.711 & 1.820 & \textbf{0.026} \\
\midrule
\friction{} & GP & 35/100 & -- & -- & 9.693 & -- & 9.683 & -- \\
 & \cfg{X}{4} & 20/30 & \textbf{0.003} & \textbf{\boldmath$<0.001$} & 9.542 & 0.091 & 9.551 & 0.156 \\
 & \cfg{A}{4} & 15/30 & 0.199 & 0.061 & 9.528 & \textbf{0.049} & 9.724 & 0.645 \\
 & \cfg{S}{4} & 14/30 & 0.286 & 0.129 & 9.621 & 0.603 & 9.445 & \textbf{0.012} \\
 & \cfg{M}{4} & 13/30 & 0.518 & 0.198 & 9.508 & 0.090 & 9.466 & 0.178 \\
\bottomrule
\end{tabular*}
\end{table*}

\subsection{Mechanism behavior in paired snapshots}\label{sec:res-mechanisms}

Tables~\ref{tab:codex-x}--\ref{tab:codex-m} report offspring, parent choices, and surviving populations from the intervention generation $g$, one table per mechanism. Both branches start from the snapshot population, called the starting population below. An LLM/GP entry gives two medians, one per branch, of seed-level means over snapshots; each $p$ comes from a two-sided Wilcoxon signed-rank test of those paired means.

Table~\ref{tab:codex-x} compares offspring produced by LLM crossover/mutation and GP variation from the same parent sets.
A child improves on its better parent by at least 1\% if its \rmsevalid{} is at most 0.99 times the lower \rmsevalid{} of its parents.

The identical-parents row restricts this measure to crossovers of two identical parents.
A child dominates a parent if it is no worse in both \rmsevalid{} and complexity, and is either smaller or has at least 1\% lower \rmsevalid{} than that parent.
A child is worse than both parents if its \rmsevalid{} is higher than that of each parent. It repeats a parent's point if it has the same \rmsevalid{} and complexity as one of its parents, which in practice makes it a copy. The size ratio is a child's size divided by the size of its larger parent, as a median over the children. A new expression is one absent from the starting population. A child survives as a new expression if its expression is new and the survival step of generation $g$ takes it into the next population.

\begin{table*}[!t]
\centering
\caption{Analysis of GP and LLM crossover/mutation on the same parent sets.}
\label{tab:codex-x}
\footnotesize
\begin{tabular*}{\textwidth}{@{\extracolsep{\fill}}>{\raggedright\arraybackslash}p{0.36\textwidth}rrrrrr@{}}
\toprule
 & \multicolumn{2}{c}{Resistors} & \multicolumn{2}{c}{Pressure} &
 \multicolumn{2}{c}{Friction} \\
\cmidrule(lr){2-3}\cmidrule(lr){4-5}\cmidrule(l){6-7}
Measure & LLM/GP & $p$ & LLM/GP & $p$ & LLM/GP & $p$ \\
\midrule
Improves on better parent by $\geq1\%$ (\%) & 18/2 & $<.001$ & 3/1 & $<.001$ & 10/1 & $<.001$ \\
Identical parents: improves by $\geq1\%$ (\%) & 35/0 & $<.001$ & 5/0 & .001 & 17/0 & $<.001$ \\
Dominates a parent (\%) & 1.3/0.4 & $<.001$ & 0.7/0.8 & .909 & 1.7/0.2 & $<.001$ \\
Worse than both parents (\%) & 43/50 & $<.001$ & 55/58 & .077 & 39/52 & $<.001$ \\
Repeats a parent's point (\%) & 6/33 & $<.001$ & 5/13 & $<.001$ & 9/23 & $<.001$ \\
Larger than larger parent (\%) & 49/17 & $<.001$ & 23/19 & .011 & 42/19 & $<.001$ \\
Child/larger parent size ratio & 1.17/1.00 & $<.001$ & 0.89/0.97 & $<.001$ & 1.06/0.99 & $<.001$ \\
Survives as new expression (\%) & 6.9/2.2 & $<.001$ & 9.2/5.3 & $<.001$ & 7.2/2.3 & $<.001$ \\
\bottomrule
\end{tabular*}
\end{table*}

Table~\ref{tab:codex-a} compares offspring from LLM analysis-based generation and GP variation from the same starting population.

Each child's error rank, front extension, and survival are evaluated against the starting population.
A child's error rank is the fraction of the starting population with lower \rmsevalid{}, from 0 (best) to 1 (worst). A child extends the starting front if no member of the starting population dominates its (\rmsevalid{}, complexity) point and no member lies at that point. A child is worse than all population members if its \rmsevalid{} is higher than that of every member. The distinct-expression and distinct-structure rows give the number of different expressions, or structures, among a snapshot's children as a percentage of those children.
The distinct-structure measure replaces numeric constants with placeholders before counting unique forms.
A constant-only child contains no input variable. Input variables used is the mean number of distinct variables in a child. The rows below the rule concern the prompt's lower bound on constant magnitudes, $10^{-6}$ on \pressure{} and $10^{-3}$ on the other problems, and describe the LLM branch only. The first gives the percentage of the well-performing expressions shown in the prompt, the best individuals of its first call (see Section~\ref{sec:llm-mechanisms}), that hold a nonzero constant below the bound in magnitude. The second compares the error ranks of LLM children that hold such a constant after constant fitting with those of the other LLM children. Its entries on \resistors{} and \friction{} are omitted because at most two seeds have such children.

\begin{table*}[!t]
\centering
\caption{Analysis of GP crossover/mutation and LLM analysis-based generation from the same starting population.}
\label{tab:codex-a}
\footnotesize
\begin{tabular*}{\textwidth}{@{\extracolsep{\fill}}>{\raggedright\arraybackslash}p{0.36\textwidth}rrrrrr@{}}
\toprule
 & \multicolumn{2}{c}{Resistors} & \multicolumn{2}{c}{Pressure} &
 \multicolumn{2}{c}{Friction} \\
\cmidrule(lr){2-3}\cmidrule(lr){4-5}\cmidrule(l){6-7}
Measure & LLM/GP & $p$ & LLM/GP & $p$ & LLM/GP & $p$ \\
\midrule
Child's RMSE rank & .31/.48 & $<.001$ & .59/.57 & .428 & .22/.48 & $<.001$ \\
Distinct expressions (\%) & 100/70 & $<.001$ & 100/95 & $<.001$ & 99/82 & $<.001$ \\
Distinct structures (\%) & 58/64 & .210 & 49/86 & $<.001$ & 45/76 & $<.001$ \\
Constant-only children (\%) & 0/7.9 & $<.001$ & 0/12.2 & $<.001$ & 0/6.4 & $<.001$ \\
Input variables used & 1.99/1.28 & $<.001$ & 2.62/1.81 & $<.001$ & 2.67/1.66 & $<.001$ \\
Extends starting front (\%) & 11.3/2.2 & $<.001$ & 5.6/3.1 & .002 & 15.8/1.8 & $<.001$ \\
Worse than all population members (\%) & 20/37 & $<.001$ & 34/27 & .007 & 6/27 & $<.001$ \\
Survives as new expression (\%) & 4.5/2.3 & $<.001$ & 3.1/5.4 & .004 & 5.4/2.3 & $<.001$ \\
\midrule
Well-performing shown below the bound (\%) & 2 & -- & 21 & -- & 0 & -- \\
RMSE rank, with/without such constant & -- & -- & .29/.62 & .004 & -- & -- \\
\bottomrule
\end{tabular*}
\end{table*}

Table~\ref{tab:codex-s} compares LLM and GP parent choices and the GP-produced offspring resulting from those choices.

A parent's error rank is defined as a child's in Table~\ref{tab:codex-a}.
The most-picked row gives the percentage of selected parents that are copies of the most often selected expression.
The mutation/crossover ratio divides the number of mutation operations by the number of crossover ones. Survival as a new expression is defined as in Table~\ref{tab:codex-x}.

\begin{table*}[!t]
\centering
\caption{Analysis of GP and LLM parent selection choices made from the same population, followed in both branches by GP variation.}
\label{tab:codex-s}
\footnotesize
\begin{tabular*}{\textwidth}{@{\extracolsep{\fill}}>{\raggedright\arraybackslash}p{0.36\textwidth}rrrrrr@{}}
\toprule
 & \multicolumn{2}{c}{Resistors} & \multicolumn{2}{c}{Pressure} &
 \multicolumn{2}{c}{Friction} \\
\cmidrule(lr){2-3}\cmidrule(lr){4-5}\cmidrule(l){6-7}
Measure & LLM/GP & $p$ & LLM/GP & $p$ & LLM/GP & $p$ \\
\midrule
Parent's RMSE rank & .13/.16 & $<.001$ & .27/.32 & $<.001$ & .18/.22 & $<.001$ \\
Parent's size & 7.0/5.4 & $<.001$ & 14.1/11.7 & $<.001$ & 9.3/7.6 & $<.001$ \\
Picks of most-picked expression (\%) & 26/53 & $<.001$ & 12/18 & $<.001$ & 17/36 & $<.001$ \\
Mutation/crossover ratio & .61/.33 & $<.001$ & .35/.35 & .715 & .43/.33 & $<.001$ \\
Child survives as new expression (\%) & 3.6/2.1 & $<.001$ & 5.7/5.4 & .171 & 3.4/2.3 & $<.001$ \\
\bottomrule
\end{tabular*}
\end{table*}

Table~\ref{tab:codex-m} compares LLM and GP survival choices from the same 100 candidates and the resulting populations.
The candidates' first-front row counts the distinct (\rmsevalid{}, complexity) points on the candidates' first Pareto front.

The retained first-front row gives the percentage of these points of which at least one copy survives. The distinct-expression row counts the different expressions among the survivors.

\begin{table*}[!t]
\centering
\caption{Analysis of GP and LLM survival choices of 50 survivors from the same 100 candidates.}
\label{tab:codex-m}
\footnotesize
\begin{tabular*}{\textwidth}{@{\extracolsep{\fill}}>{\raggedright\arraybackslash}p{0.36\textwidth}rrrrrr@{}}
\toprule
 & \multicolumn{2}{c}{Resistors} & \multicolumn{2}{c}{Pressure} &
 \multicolumn{2}{c}{Friction} \\
\cmidrule(lr){2-3}\cmidrule(lr){4-5}\cmidrule(l){6-7}
Measure & LLM/GP & $p$ & LLM/GP & $p$ & LLM/GP & $p$ \\
\midrule
Candidates' distinct first-front points & 8.6 & -- & 18.3 & -- & 13.6 & -- \\
Distinct first-front points retained (\%) & 97/100 & $<.001$ & 89/100 & $<.001$ & 93/100 & $<.001$ \\
Children among survivors (\%) & 54/26 & $<.001$ & 45/11 & $<.001$ & 57/17 & $<.001$ \\
Mean size of survivors & 6.2/3.6 & $<.001$ & 12.6/9.1 & $<.001$ & 8.9/5.1 & $<.001$ \\
Distinct expressions after survival & 27.4/8.9 & $<.001$ & 39.8/22.9 & $<.001$ & 35.2/13.6 & $<.001$ \\
Best \rmsevalid{} after survival & .2753/.2752 & .317 & .002366/.002366 & .180 & 15.69/15.68 & .068 \\
\bottomrule
\end{tabular*}
\end{table*}

\subsection{Computational and token costs}\label{sec:res-cost}

Table~\ref{tab:token-cost} reports the LLM usage logged in the complete runs. For its per-generation columns, we sum all calls belonging to one LLM generation, then take the median across generations of all runs. The per-run columns instead take the median of each run's token and USD totals. The logged USD amounts are API charges.

\begin{table*}[!t]
\centering
\caption{Median LLM usage and recorded API cost of complete runs. Token columns are in thousands. The number of LLM generations per run is 18 for \resistors{} and 37 for the other problems.}
\label{tab:token-cost}
\footnotesize
\begin{tabular*}{\textwidth}{@{\extracolsep{\fill}}llrrrrr@{}}
\toprule
 & & \multicolumn{2}{c}{Per LLM generation} &
 \multicolumn{3}{c}{Per run} \\
\cmidrule(lr){3-4}\cmidrule(l){5-7}
Problem & Configuration & Input & Output & Input & Output & USD \\
\midrule
\resistors{} & \cfg{X}{4} & 7.32 & 0.98 & 131.5 & 17.5 & 0.081 \\
 & \cfg{A}{4} & 2.36 & 1.42 & 43.1 & 25.9 & 0.059 \\
 & \cfg{S}{4} & 11.39 & 0.21 & 208.6 & 3.7 & 0.089 \\
 & \cfg{M}{4} & 5.07 & 0.10 & 91.3 & 1.8 & 0.039 \\
\midrule
\pressure{} & \cfg{X}{4} & 10.50 & 1.52 & 394.2 & 56.5 & 0.248 \\
 & \cfg{A}{4} & 3.38 & 1.68 & 123.3 & 64.4 & 0.155 \\
 & \cfg{S}{4} & 15.07 & 0.19 & 573.4 & 7.1 & 0.241 \\
 & \cfg{M}{4} & 5.00 & 0.10 & 185.0 & 3.7 & 0.080 \\
\midrule
\friction{} & \cfg{X}{4} & 7.83 & 1.14 & 300.2 & 43.2 & 0.189 \\
 & \cfg{A}{4} & 2.55 & 1.77 & 94.9 & 64.6 & 0.142 \\
 & \cfg{S}{4} & 11.42 & 0.19 & 434.2 & 7.3 & 0.185 \\
 & \cfg{M}{4} & 4.84 & 0.10 & 178.9 & 3.7 & 0.077 \\
\bottomrule
\end{tabular*}
\end{table*}

\section{Discussion}
\label{sec:discussion}

\subsection{Reaching the \successregion{}}

On \friction{}, \cfg{X}{4} reached the \successregion{} in 20/30 runs (67\%), compared with 35/100 (35\%) for GP. Both the \successrateadj{} and first-attainment comparisons favored \cfg{X}{4} ($p=0.003$ and $p<0.001$, respectively). On \resistors{}, \cfg{A}{4} reached the success region in 17/30 runs (57\%), compared with 33/100 (33\%) for GP. Its \successrateadj{} ($p=0.031$) and first-attainment comparison ($p=0.007$) also favored the LLM configuration. On \pressure{}, \cfg{M}{4} had the highest observed \successrate{}, 20/30 (67\%) versus 48/100 (48\%) for GP, but neither its \successrateadj{} ($p=0.0956$) nor first-attainment comparison ($p=0.139$) showed a statistically significant advantage.
The complete-run attainment gains thus appear to be configuration- and problem-dependent.

Among runs that reached the \successregion{}, every configuration on \resistors{} had a numerically zero median best \rmsetest{}. On \friction{}, \cfg{A}{4} had a lower median than GP (9.528 versus 9.693; $p=0.0490$), while no other comparison of this measure had $p<0.05$ (see Table~\ref{tab:attainment}).

Unlike the \successregion{} measure, the final-population measure covers every run and places no bound on model complexity.
On \pressure{}, \cfg{M}{4} had a lower median best final \rmsetest{} than GP ($1.820\cdot10^{-3}$ versus $1.854\cdot10^{-3}$; $p=0.0258$), whereas \cfg{A}{4} had a higher one ($1.965\cdot10^{-3}$ versus $1.854\cdot10^{-3}$; $p=0.0458$).
On \friction{}, \cfg{S}{4} had a lower median than GP (9.445 versus 9.683; $p=0.0122$).
No other final-population comparison had $p<0.05$. Neither \cfg{M}{4} on \pressure{} nor \cfg{S}{4} on \friction{} established a \successrateadj{} advantage, and their lowest-error final models exceeded the \successregion{} complexity bound in 30/30 and 27/30 runs, respectively. A low final-population error can therefore describe an overly large model rather than a compact solution.

\subsection{Validation-front gains in snapshots}

LLM crossover/mutation produced the most consistent local gain in the paired GP-run snapshots.
At $k=1$, its LLM branch gained more validation accuracy than GP in 28/30 seeds on \resistors{}, 24/30 on \pressure{}, and 30/30 on \friction{}.
At $k=3$, the corresponding counts were 27/30, 22/30, and 30/30 (all six $p<0.001$; see~Figure~\ref{fig:snapshot-paired}). At $k=1$, the mean additional reduction in \rmsevalid{} at equal complexity was 4.42\%, 0.419\%, and 3.29\%, respectively.
The persistence through two further GP generations suggests that the effect of the new expressions lasts beyond the intervention generation.

LLM analysis-based generation also gained more than GP crossover and mutation at both endpoints on \resistors{} and \friction{} (each $p<0.001$).
On \pressure{}, GP gained more in 19/30 seeds versus 11/30 for the LLM at $k=1$ ($p=0.0497$); the $k=3$ comparison was inconclusive ($p=0.5$). LLM parent selection produced no significant seed-level gain at either endpoint on any problem (all $p\geq0.064$).

Immediately after LLM survival ($k=1$), most seeds tied. GP gained more in 7/30 seeds on \resistors{}, 11/30 on \pressure{}, and 9/30 on \friction{}, while the LLM gained more in none (all $p\leq0.0083$). After two further GP generations, the LLM branch led in 23/30 \friction{} seeds ($p<0.001$)
The differences on \resistors{} and \pressure{} were inconclusive ($p=0.48$ and $p=0.29$).

The \pressure{} results illustrate the limit of extrapolating from one intervention to a complete run: LLM crossover/mutation improved the snapshot front (see Figure~\ref{fig:snapshot-paired}), but its complete-run \successrateadj{} comparison with GP was inconclusive (see Table~\ref{tab:attainment}). A snapshot starts both branches from an identical population, whereas a complete run repeatedly changes its trajectory. The heatmap also evaluates \rmsevalid{} at equal complexity, while the \successregion{} uses \rmsetest{} and a complexity bound.

\subsection{Mechanism behavior in paired snapshots}

This subsection analyzes the behavior of the LLM mechanisms in comparison with their GP counterparts. The analyses use the snapshot experiments (see Section~\ref{sec:configurations}). Tables~\mbox{\ref{tab:codex-x}--\ref{tab:codex-m}} contain 26 LLM-versus-GP comparisons that cover all three problems.

\paragraph{LLM crossover/mutation \textnormal{(see Table~\ref{tab:codex-x})}} Given the same parents, LLM children beat the better parent's \rmsevalid{} by at least 1\% more often than GP children on all three problems with $p<0.001$. On every problem, LLM children also repeated a parent's point less often and supplied more new expressions that survived. A crossover of two identical parents served as a refinement step. Of such LLM children, 35\%, 5\%, and 17\% beat the parent by at least 1\%, versus none of the GP children.

The size of LLM children depended on the size of their parents. GP-selected parents were largest on \pressure{} (11.7 nodes, versus 5.4 and 7.6; see Table~\ref{tab:codex-s}). There, LLM children were smaller than their larger parent (median size ratio 0.89 versus 0.97 for GP). On \resistors{} and \friction{}, they were larger (1.17 versus 1.00 and 1.06 versus 0.99; all $p<0.001$). This accounts for the small gap on \pressure{} in children larger than the larger parent (23\% versus 19\%; $p=0.011$), compared with 49\% versus 17\% on \resistors{} and 42\% versus 19\% on \friction{}. Parent domination was more frequent on \resistors{} (1.3\% versus 0.4\%) and \friction{} (1.7\% versus 0.2\%; both $p<0.001$), but not on \pressure{} (0.7\% versus 0.8\%; $p=0.909$). The improved error of many offspring therefore does not imply a Pareto improvement over their parents.

\paragraph{LLM analysis-based generation \textnormal{(see Table~\ref{tab:codex-a})}} The form of the LLM's children was the same on all three problems. Nearly all had distinct expressions. None consisted of a constant alone, versus 7.9\%, 12.2\%, and 6.4\% of GP children. They used nearly every input variable, on average 1.99 of 2 on \resistors{} and 2.62 and 2.67 of 3 on \pressure{} and \friction{}, versus 1.28, 1.81, and 1.66 for GP (all $p<0.001$). Many of these expressions, however, were constant variants of a few forms. Only 58\%, 49\%, and 45\% of its children had distinct structures. GP's share varied more (64\%, 86\%, and 76\%), so the difference was significant on \pressure{} and \friction{} (both $p<0.001$) but not on \resistors{} ($p=0.210$).

The quality of these children, in contrast, reversed on \pressure{}. On \resistors{} and \friction{}, LLM children had better validation-error ranks, more often extended the starting front, were less often worse than every starting-population member, and more often survived as new expressions. On \pressure{}, the error ranks were similar (0.59 versus 0.57; $p=0.428$). LLM children still extended the starting front more often (5.6\% versus 3.1\%; $p=0.002$). However, they were more often worse than every member (34\% versus 27\%; $p=0.007$) and less often survived as new expressions (3.1\% versus 5.4\%; $p=0.004$).

The prompt's lower bound on constant magnitudes ($10^{-6}$ on \pressure{}, $10^{-3}$ otherwise) offers an explanation for this reversal.
The LLM respected the bound on every problem. None of its children in these snapshots was written with a constant below it. The bound, however, excluded part of the good models on \pressure{} only. There, 21\% of the well-performing expressions shown in the prompt held a constant below it, versus 2\% on \resistors{} and none on \friction{}. On \pressure{}, the LLM children that acquired such a constant during constant fitting ranked better than the other LLM children (error rank 0.29 versus 0.62; $p=0.004$).
The LLM children that extended the starting front thus did not offset the weaker typical LLM child on \pressure{}, which helps explain the GP-favoring immediate snapshot comparison there.

\paragraph{LLM parent selection \textnormal{(see Table~\ref{tab:codex-s})}} The LLM chose parents by the same criteria on all three problems. It preferred lower-error, larger, and less repeatedly selected parents. On \pressure{}, for example, the selected parents had error ranks of 0.27 versus 0.32 and mean sizes of 14.1 versus 11.7 nodes for LLM versus GP (both $p<0.001$). The difference in newly surviving expressions on \pressure{} was inconclusive (5.7\% versus 5.4\%; $p=0.171$), consistent with the absence of a significant snapshot-front gain for parent selection.

The choice between mutation and crossover, by contrast, depended on the problem. The LLM wrote 0.61, 0.35, and 0.43 mutation lines per crossover line, versus GP's 0.33, 0.35, and 0.33 mutation pairs per crossover pair. Its ratio was higher than GP's on \resistors{} and \friction{} (both $p<0.001$), but not on \pressure{} ($p=0.715$).

\paragraph{LLM survival \textnormal{(see Table~\ref{tab:codex-m})}} LLM survival followed the same logic on all three problems. Compared with GP, it retained more children, larger individuals, and more distinct expressions, but fewer distinct points of the candidates' first Pareto front (all $p<0.001$). The problems differed only in degree. On \pressure{}, the candidates' first fronts were the largest (18.3 distinct points per snapshot, versus 8.6 on \resistors{} and 13.6 on \friction{}), and the LLM retained the smallest share of them (89\%, versus 97\% and 93\%). No problem showed a significant difference in the best immediate \rmsevalid{}; on \friction{}, the medians were 15.69 versus 15.68 ($p=0.068$). On \friction{}, children formed 57\% of survivors versus 17\% under GP. The altered survivor pool offers a possible route to the delayed \friction{} advantage, although these measures do not isolate which change caused it.

The results show that \pressure{} benefited least from the LLM mechanisms. We hypothesize that this is because the static prompts do not adapt to data of various scales. The \pressure{} target has a standard deviation of 0.006~bar/s, while $u_\mathrm{v}$ and $u_\mathrm{f}$ reach 92\% and 31~l/min, so good models need constants spanning several orders of magnitude. The prompts give no variable ranges from which the LLM could infer such constants. GP variation replaces one subtree and keeps the rest of the parent, so all constants outside the new subtree enter constant fitting with their already fitted values. The LLM writes each child in full, and on \pressure{} its children shrank more relative to their larger parent than GP children did (size ratio 0.89 versus 0.97; Table~\ref{tab:codex-x}). The prompts also discourage constants below $10^{-6}$, yet 21\% of the well-performing expressions shown to the LLM in analysis-based generation contained such a constant. The GP baseline reached the \successregion{} in 48\% of \pressure{} runs, versus 33\% and 35\% on the other problems (Table~\ref{tab:attainment}). This left the LLM configurations less room to improve.

\subsection{Computational and token costs}

Across all three problems, \cfg{A}{4} had the lowest median input-token use per run, while \cfg{M}{4} had the lowest recorded API charge and \cfg{S}{4} used the most input tokens per LLM generation (see Table~\ref{tab:token-cost}). On \pressure{}, \cfg{A}{4} used 123.3 thousand input tokens per run versus 573.4 thousand for \cfg{S}{4}; \cfg{M}{4} incurred USD 0.080 per run versus USD 0.248 for \cfg{X}{4}. The cheapest configuration did not yield the strongest or most consistent performance gain. These API charges exclude GP computation and wall time, so equal-total-cost comparisons remain open.

\section{Conclusion}\label{sec:conclusion}

We asked where in GP a lightweight LLM adds the most to solution quality and convergence speed, and at what token cost. Our results point to expression generation. With GP doing the search and GPT-4.1 mini acting only in every fourth generation, LLM crossover/mutation improved the population most consistently, and the improvement outlasted the intervention. Analysis-based generation helped on two of the three problems. The LLM's choices of parents and survivors added less. They followed consistent criteria, but parent selection gave no gain, and survival helped only later and on one problem. The LLM is thus most useful when it rewrites the expressions themselves, and a cheap model without reasoning can fill this role.

In complete runs, the gains in convergence speed and solution quality depended on the problem. Two LLM configurations reached the \successregion{} more often and earlier than GP, each on a different problem, but none did so on \pressure{}. Solution quality among successful runs improved in only one case. A local improvement in one generation therefore does not guarantee a better complete run. Problem-specific factors, such as a prompt constraint that excludes good models, can cancel it.

The cost of this assistance was low. The cheapest configurations, however, did not give the most consistent gains. A lightweight LLM inside GP is therefore a low-cost alternative to agentic solvers, when it generates expressions and its mechanism suits the problem.

Future work should compare configurations at equal total cost, including GP computation, and adapt the mechanism and its prompt constraints to the problem during the run.

\section*{Acknowledgements}\label{sec:acknowledgements}

This work was co-funded by the European Union under the project ROBOPROX (reg.\ no.\ CZ.02.01.01/00/22\_008/0004590). 
This work has also received funding from the European Union's Horizon Europe research and innovation programme under grant agreement No 101070254 (CoreSense). 
Views and opinions expressed are however those of the authors only and do not necessarily reflect those of the European Union or the European Commission. Neither the European Union nor the European Commission can be held responsible for them.

\bibliographystyle{elsarticle-num}
\bibliography{references}

\clearpage
\appendix
\section{Prompts of the LLM mechanisms}\label{app:prompts}

\lstdefinestyle{prompt}{
  basicstyle=\ttfamily\scriptsize, columns=fullflexible, keepspaces=true, breaklines=true,
  breakatwhitespace=true, postbreak=\mbox{\textcolor{gray}{$\hookrightarrow$}\space},
  frame=single, rulecolor=\color{gray}, framesep=3pt, xleftmargin=3pt, xrightmargin=3pt,
  aboveskip=4pt, belowskip=6pt, showstringspaces=false, upquote=true,
  moredelim=[s][\color{blue!60!black}]{\{}{\}}
}

This appendix lists the prompts of the four LLM mechanisms of Section~\ref{sec:llm-mechanisms} as they were sent in the reported runs. Each request is a conversation that starts with a system message and a user message. When the validator rejects part of an answer (Section~\ref{sec:validation}), the next call repeats these messages and adds the answer and a retry message, which asks only for the items still missing (LLM survival may instead ask for a complete new selection); a request ends after at most five calls. Text in braces is filled in at run time:
\begin{itemize}
  \item \texttt{\{binary operators\}} and \texttt{\{unary operators\}} list the function set of the problem, e.g., \texttt{add(a, b), sub(a, b), mul(a, b), div(a, b)} and \texttt{sin(a), tanh(a)};
  \item \texttt{\{variables\}} lists the anonymized inputs, \texttt{x0, x1} on \resistors{} and \texttt{x0, x1, x2} on \pressure{} and \friction{};
  \item \texttt{\{expression\}}, \texttt{\{rmse\}}, \texttt{\{size\}}, \texttt{\{rank\}}, and \texttt{\{crowding\}} describe an individual: its expression in prefix notation, its \rmsevalid{}, its complexity, its non-dominated rank, and its crowding distance;
  \item \texttt{\{reason\}} is the reason for rejecting one item of the previous answer, one line per rejected item.
\end{itemize}
All other numbers are those of the reported runs: a population of 50 individuals, requests for 10 parent sets or 10 children, a reuse cap of 5, and 100 survival candidates. No run used constraints, so the lines that the prompts contain only with constraints are left out.

\subsection{LLM parent selection}\label{app:prompt-selection}

Five requests per generation, each for 10 parent sets.

\begin{lstlisting}[style=prompt, title={System message}]
You are a selection function inside a genetic programming system for symbolic regression.

You select parents and decide the operation:
    - Output 'i,j' for CROSSOVER between individuals i and j
    - Output 'i' for MUTATION of individual i

You will be given 50 expressions with the following performance indicators:
    - rmse (lower is better): root mean squared error on validation data
    - size (lower is better): number of nodes
    - rank (lower is better): Pareto front rank using "rmse", and "size" as defined above
    - crowding (higher is better): diversity score within a "rank"

Selection goals (in priority order):
    1) Maintain progress: favor good tradeoff solutions from the best "rank".
    2) Prefer simplicity when quality is similar: if two individuals have the same "rank" and similar "rmse" values, prefer the one with the smaller "size".
    3) Maintain diversity: avoid selecting only near-duplicate expression structures; mix different shapes/sizes/operations. Favor diverse choices by using higher "crowding".
    4) Keep selection pressure: re-using strong individuals is allowed, but limited by caps as defined below.

Hard output rules:
    - Output exactly 10 lines.
    - Each line is either 'i' or 'i,j' (0 <= i,j < 50).
    - If 'i,j', then i != j.
    - Do not output any extra text.

Reuse caps:
    - You MAY reuse indices across lines.
    - However, do not select the same index more than 5 times in total in this generation.
\end{lstlisting}

\begin{lstlisting}[style=prompt, title={User message}]
Select 10 parents to be used in this generation.{reuse-cap note}

Population:
0) expr={expression} | rmse={rmse} | size={size} | rank={rank} | crowding={crowding}
...
49) expr={expression} | rmse={rmse} | size={size} | rank={rank} | crowding={crowding}
\end{lstlisting}

From the second request of a generation on, once an individual has been chosen four or five times, \texttt{\{reuse-cap note\}} reads:

\begin{lstlisting}[style=prompt, title={Reuse-cap note (after an empty line)}]
Indices selected earlier in this generation count towards the reuse cap:
- Indices that already reached the generation cap (5) and must NOT be used: {indices}
- Indices that may be used only ONCE more before reaching the cap: {indices}
\end{lstlisting}

\begin{lstlisting}[style=prompt, title={Retry message}]
Some lines were rejected.

Reasons:
- {reason}

Now output ONLY {n} NEW line(s).
Rules:
- Exactly {n} lines
- Each line is either 'i' or 'i,j', no extra text
- 0 <= i,j < 50
- Indices that already reached the generation cap (5) and must NOT be used: {indices}
- Indices that may be used only ONCE more before reaching the cap: {indices}
\end{lstlisting}

\subsection{LLM crossover/mutation}\label{app:prompt-crossover}

Five requests per generation, each for the 10 children of 10 parent sets.

\begin{lstlisting}[style=prompt, title={System message}]
You are an offspring generator inside a genetic programming system for symbolic regression.

Your task is to generate offspring that are:
    - likely to reduce rmse,
    - diverse,
    - and simple enough to generalize well on unknown data.

Allowed operators:
    - Binary: {binary operators}
    - Unary: {unary operators}
Variables: {variables}
Constants:
    - all constants must be floats (e.g., 2.0, 3.14, not 2 or 3)
    - avoid extremely small constants (absolute value < 1e-6)
    - avoid extremely large constants (absolute value > 1e3)

Output format:
    - Output exactly ONE expression per task, one per line, no extra text.

Rules:
    - Do NOT output any parent unchanged.
    - Do NOT produce children that are near-trivial or degenerate form such as:
      - add(x, 0.0), sub(x, 0.0), mul(x, 1.0), mul(x, 0.0)
      - repeated unary nesting deeper than 2
    - Do NOT produce expressions that only differ from a parent by changing one constant slightly.
    - Children generated across tasks should not be too similar to one another. If they are structurally similar, their constants should differ substantially.
    - Prefer expressions that are already close to simplified form.
    - Avoid unnecessary wrappers or neutral operations.
    - Prefer arguments to unary operators that depend on variables or simple variable-based subexpressions, not constants.
    - If a child can be made simpler without changing its qualitative behavior, output the simpler version.

Heuristics for good children:
    - Make a meaningful structural change from the parent(s).
    - Prefer reusing useful parent subtrees in a cleaner way.
    - Favor simple interactions between variables over complicated nested nonlinearities.
    - Keep expressions moderate in size and easy to interpret.
\end{lstlisting}

\begin{lstlisting}[style=prompt, title={User message}]
Generate 10 children (one per task).

Recently generated children in this generation (avoid producing something too similar to these):
{recent children}

Tasks:
{tasks}

Parent metadata is provided as guidance:
  - rmse (lower is better): root mean squared error on validation data
  - size (lower is better): number of nodes in the expression tree
Use this metadata to decide what to preserve, simplify, or recombine.

Output exactly 10 lines, line t = child for Task t.
\end{lstlisting}

\texttt{\{recent children\}} lists the last 20 children of the generation, one per line as \texttt{- \{expression\}}, or reads \texttt{None}. \texttt{\{tasks\}} lists the 10 tasks, separated by empty lines, each in one of two forms:

\begin{lstlisting}[style=prompt, title={Task formats}]
Task {t}: CROSSOVER
Parent A: expr={expression} | rmse={rmse} | size={size}
Parent B: expr={expression} | rmse={rmse} | size={size}

Task {t}: MUTATION
Parent A: expr={expression} | rmse={rmse} | size={size}
\end{lstlisting}

\begin{lstlisting}[style=prompt, title={Retry message}]
Some expressions were rejected.

Reasons:
- {reason}

Now generate ONLY {n} NEW expression(s) for the remaining tasks:

{remaining tasks}

Rules:
- One expression per remaining task, one per line
- Do NOT output any parent unchanged
- Avoid neutral forms like add(x,0.0), sub(x,0.0), mul(x,1.0)
- Avoid very small constants (abs(c) < 1e-6) and very large constants (abs(c) > 1e3)
- Avoid constant-only arguments inside unary operators
- Avoid repeated unary nesting beyond depth 2
- Prefer simpler expressions over more complex ones
- Do not repeat any recent child shown above
- No extra text
\end{lstlisting}

\subsection{Analysis-based generation}\label{app:prompt-analysis}

One request per generation in two calls of the same conversation: the analysis call, and the generation call, which follows the LLM's answer to the analysis call.

\begin{lstlisting}[style=prompt, title={Analysis call: system message}]
You are analyzing expressions for symbolic regression.

You will be given two sets of expressions in functional prefix notation:
    - 10 well-performing
    - 10 poorly-performing

Metrics provided for each expression:
  - rmse (lower is better): root mean squared error on validation data
  - size (lower is better): number of nodes

Operators:
    - Binary: {binary operators}
    - Unary: {unary operators}
Variables: {variables}

Your task is to identify patterns that correlate with good performance vs poor performance.

Output format:
Patterns in well-performing expressions:
  W1) ...
  W2) ...
  W3) ...
Patterns in poorly-performing expressions:
  P1) ...
  P2) ...
  P3) ...
\end{lstlisting}

\begin{lstlisting}[style=prompt, title={Analysis call: user message}]
Well-performing expressions:
- expr={expression} | rmse={rmse} | size={size}
...
- expr={expression} | rmse={rmse} | size={size}

Poorly-performing expressions:
- expr={expression} | rmse={rmse} | size={size}
...
- expr={expression} | rmse={rmse} | size={size}
\end{lstlisting}

The two lists hold the ten best and the ten worst individuals of the population, ordered by non-dominated rank and, within a rank, by \rmsevalid{}. In the generation call, \texttt{\{w\}} and \texttt{\{p\}} are the numbers of W and P patterns in the LLM's answer to the analysis call. The list of recent expressions always reads \texttt{None}, because analysis-based generation creates the first children of its generation.

\begin{lstlisting}[style=prompt, title={Generation call: user message}]
You are an offspring generator inside a genetic programming system for symbolic regression.

Your job is to generate offspring that are:
    - likely to reduce rmse,
    - diverse,
    - and simple enough to generalize well.

Allowed operators:
    - Binary: {binary operators}
    - Unary: {unary operators}
Variables: {variables}
Constants:
    - all constants must be floats (e.g., 2.0, 3.14, not 2 or 3)
    - avoid extremely small constants (absolute value < 1e-6)
    - avoid extremely large constants (absolute value > 1e3)

Rules:
    - Do NOT produce children that are near-trivial or degenerate form such as:
      - add(x, 0.0), sub(x, 0.0), mul(x, 1.0), mul(x, 0.0)
      - repeated unary nesting deeper than 2
    - Do NOT copy any provided expression.
    - Generated children must not be very similar to each other.
    - Prefer arguments to unary operators that depend on variables or simple variable-based subexpressions, not constants.
    - Generate expressions that are likely to exploit patterns W1-W{w} and avoid patterns P1-P{p}.
    - If a child can be made simpler without changing its qualitative behavior, output the simpler version.
    - Prefer expressions that are already close to simplified form.
    - Avoid unnecessary wrappers or neutral operations.

Heuristics for good children:
    - Favor simple interactions between variables over complicated nested nonlinearities.
    - Keep expressions moderate in size and easy to interpret.

Recent expressions to avoid (do not generate near-duplicates of these):
None

Now generate exactly 50 NEW expressions in functional prefix notation.
One expression per line. No extra text.
\end{lstlisting}

\begin{lstlisting}[style=prompt, title={Retry message}]
Some expressions were rejected.

Reasons:
- {reason}

Now output ONLY {n} NEW expression(s), one per line.

Rules:
- Use only allowed operators, variables, and float constants
- Do NOT copy provided examples (top/worst lists)
- Avoid neutral forms like add(x,0.0), sub(x,0.0), mul(x,1.0)
- Avoid very small constants (abs(c) < 1e-6) and very large constants (abs(c) > 1e3)
- Avoid constant-only arguments inside unary operators
- Avoid repeated unary nesting beyond depth 2
- Prefer simpler expressions over more complex ones
- Do NOT repeat any recent child shown above
- No extra text
\end{lstlisting}

\subsection{LLM survival}\label{app:prompt-survival}

One request per generation, for 50 of the 100 candidates (the population and its offspring). \texttt{\{operators\}} lists the operators of the function set in a fixed order, e.g., \texttt{(add, sub, mul, div, sin, tanh)}; a candidate's \texttt{opsig} counts its uses of each, \texttt{root} is its root operator, and \texttt{deg} is 1 for a degenerate form.

\begin{lstlisting}[style=prompt, title={System message}]
You are a population update operator inside a genetic programming system for symbolic regression.

You will be given a list of 100 candidate expressions with the following performance indicators:
    - front (lower is better): Pareto front rank
    - crowd (higher is better): crowding distance
    - rmse (lower is better): root mean squared error
    - size (lower is better): expression complexity
    - operator_signature: counts of operator usage in the expression, represented as a vector in the fixed order {operators}
    - root: the root operator
    - deg: 1 if the expression contains redundant or impractical subexpressions (for example add(x,0) or deeply nested unary operators such as sin(sin(sin(...)))); otherwise 0

Your task: select from the list of candidate expressions, a subset of exactly 50 expressions, represented by their indices.
When selecting expressions, follow the "Selection rules", "Diversity rules", and "Output rules" below.

Selection rules:
    1) Prefer lower "front".
    2) Within the same front, prefer higher "crowd".
    3) Only break ties using "rmse", "size", or "operator_signature".

Diversity rules:
    - Include at least 2 distinct root operators if available in candidates.
    - Select at most 5 candidates with deg=1 if applicable.

Output rules:
    - Output exactly 50 lines.
    - Each line is a single unique integer index (0 <= index < 100).
    - No extra text.
\end{lstlisting}

\begin{lstlisting}[style=prompt, title={User message}]
Return exactly 50 indices.

Candidates:
0) front={rank} | crowd={crowding} | rmse={rmse} | size={size} | opsig={operator counts} | root={root operator} | deg={0 or 1}
...
99) front={rank} | crowd={crowding} | rmse={rmse} | size={size} | opsig={operator counts} | root={root operator} | deg={0 or 1}
\end{lstlisting}

\begin{lstlisting}[style=prompt, title={Retry message after a selection that breaks a diversity rule}, escapeinside={(*@}{@*)}]
Provided selection violates diversity constraints:
- {reason}

Now output a COMPLETE NEW selection of exactly 50 unique indices.
Follow the strict selection rule ("front" asc, "crowd" desc, then "rmse"/"size"), while satisfying diversity constraints.
Output only indices, one per line, no extra text.
\end{lstlisting}

\begin{lstlisting}[style=prompt, title={Retry message after rejected lines}]
Some of the lines in your output were rejected.

Reasons:
- {reason}

Now output ONLY {n} NEW integer indices, one per line, no extra text.
Rules for the new indices:
    - 0 <= index < 100
    - Indices must be unique and must not repeat any previously accepted index
    - Follow the "Selection rules" (prefer lower front, then higher crowd)
    - Respect given diversity constraints
\end{lstlisting}

\end{document}